\documentclass[twocolumn, 10pt]{article}

\usepackage[margin=0.75in]{geometry}

\usepackage{amsmath, amssymb, amsfonts, amsthm}

\usepackage{graphicx}
\usepackage[style=numeric]{biblatex}
\usepackage{subcaption} 
\usepackage{float}      
\usepackage{placeins}   

\usepackage{tabularx}   
\usepackage{booktabs}   
\usepackage{multirow}   
\usepackage{array}      

\usepackage{microtype}  
\usepackage{xcolor}     
\usepackage[
    colorlinks=true,
    linkcolor=blue,
    citecolor=blue,
    urlcolor=blue
]{hyperref}

\title{\textbf{Interpretable Informal Settlement Detection via 2D–3D Building Morphology and Unsupervised Machine Learning}}

\author{
    Srivatsa Kulkarni\textsuperscript{*}
    \and
    Abhijit Sen\textsuperscript{*}
    \and
    Kamlesh Kumar\textsuperscript{*}
    \and
    Debarag Banerjee\textsuperscript{*}
}

\date{}

\begin{document}

\twocolumn[{%
\begin{@twocolumnfalse}

\maketitle

\begin{center}
    \small
    \textbf{L\&T Finance Limited}\\
    Kalina, Santacruz (East), Mumbai -- 400098,\\
    Maharashtra, India
\end{center}

\begin{abstract}
We propose a generalizable, interpretable and unsupervised framework for informal settlement detection and boundary delineation using 2D and 3D building morphology that is transferable across developing cities worldwide. We introduce a Grid Score based on building
count and median footprint area, extend it into an Entropic Grid
Score (EGS) incorporating Shannon entropy, and further extend the framework into the third dimension through quantile-aligned fusion of building morphology and height-adjusted density. The framework is inherently interpretable, as each mathematical component corresponds to a measurable physical characteristic of settlement morphology, rather than relying on implicitly learned feature representations typical of deep learning models. Departing from conventional fixed-threshold detection, we introduce
a percentile-driven ranking strategy that identifies informal
settlements through relative morphological extremes, allowing
score thresholds to adapt naturally to the urban fabric of each city. Selecting the top $20\%$ of ranked eligible grid cells and validating against the Mumbai Slum Rehabilitation Authority (SRA) reference boundaries, the baseline Grid Score achieves Intersection over Union (IoU) values of 0.496, 0.568, and 0.617
at 50 m, 100 m, and 200 m resolutions, respectively. The
Entropic Grid Score yields corresponding IoUs of 0.527, 0.580,
and 0.615, while 3D morphology fusion further elevates them to
0.555, 0.606, and 0.636, with recall reaching $72.9\%$.
These IoU values exceed previously reported Sentinel-2 benchmarks for spectral thresholding (0.4389) and supervised learning (0.5445), although evaluation resolutions differ. Furthermore, combining DBSCAN with the Grid Score enables irregular settlement boundary delineation and identifies candidate settlements absent from historical SRA records. The proposed framework offers a transparent and scalable alternative to supervised settlement
mapping without requiring labelled training data.
\end{abstract}

\vspace{1em}
\end{@twocolumnfalse}
}]

\begingroup
\renewcommand{\thefootnote}{\fnsymbol{footnote}}
\footnotetext[1]{%
\textbf{Email addresses:}
Srivatsa Kulkarni:
\texttt{srivatsakulkarni@ltfs.com};
Abhijit Sen:
\texttt{abhijitsen@ltfs.com};
Kamlesh Kumar:
\texttt{kamleshkumar22@ltfs.com};
Debarag Banerjee:
\texttt{debaragbanerjee@ltfs.com}.
}
\endgroup

\section{Introduction}

Urban growth can increase pressure on housing and basic services, especially in cities where affordable housing is already limited. The United Nations Secretary-General (2017) reported that about $54\%$ of the world’s population lived in urban areas in 2015 and projected that the urban population would reach about 5 billion by 2030. The report also describes Sustainable Development Goal target, which calls for adequate housing, access to basic services, and slum upgrading by 2030 \cite{un-secretary-general-2017-sdg}. In informal settlements, households without formal addresses may face difficulties when applying for financial services that require proof of residence. Accurate settlement maps can help banks, microfinance institutions, and development organizations identify underserved areas and plan where to offer mobile banking, savings accounts, or small loans. By guiding outreach, these maps can help providers reach residents who might otherwise miss out on financial services and economic support programs. Up-to-date maps of informal settlements can help health teams plan outreach and municipalities identify flood-prone areas with limited emergency access.

Early efforts to map informal settlements such as those in Mumbai relied on
municipal surveys and censuses. A survey in 1956--1957 recorded 144 slum localities, and Maharashtra conducted a Census of Hutments in 1976 \cite{MaharashtraGazetteer}. Census data later supported quantitative mapping. In Delhi, Baud et al.~\cite{Baud2008} combined
ward-level census indicators into an index of multiple deprivation. Subsequent work examined whether settlement layout could help identify candidate areas at a finer scale. Kit et al.~\cite{Kit2012} measured the distribution of gaps in built-up areas in Hyderabad, while Kohli et al.~\cite{Kohli2012} organized physical indicators at the surrounding-area, settlement, and building levels.
Kuffer et al.~\cite{Kuffer2014} combined patch size, density, and layout into an Unplanned Settlement Index. In Pune, Kohli et al.~\cite{Kohli2016Pune} used image texture, segment size, and built-up cover. Taubenböck et al.~\cite{Taubenbck2018} then used building size and density to characterize settlement patterns across cities, documenting substantial variation between locations.Automated mapping has since expanded through convolutional networks, transfer learning, and spectral indices
\cite{Mboga2017,Verma2019,Wurm2019,Peng2023,Lu2024}. Recent studies have also examined how to map settlements with limited manual labels \cite{Lee2025Slum} and how to capture differences within and between settlements \cite{Abascal2022Morph,Nascimento2025}.
Building footprints provide a direct way to measure these physical
patterns. Recent methods have used them alongside road networks
or other geospatial features to characterize settlement form
\cite{Hafner2025,Bettencourt2025,Yang2026}.

In this work, we approach informal settlement detection as a
problem of understanding urban structure rather than simply
classifying satellite imagery. Satellite-based approaches,
including Sentinel-2 spectral mapping, have advanced the field
considerably, but remain limited by mixed-pixel effects and
sensitivity to regional roofing materials. Rather than depend
on spectral signatures or supervised classifiers that require
labelled training data, we exploit a recurring structural
characteristic of informal settlements: the dense aggregation
of small, predominantly low-rise buildings. However, building
density alone can be misleading, as dense development is not
necessarily informal. Building size, ground coverage,
morphological diversity, and vertical development must therefore be considered together. This motivates the progressive development of our Grid Score, Entropic Grid Score, and 3D morphology fusion framework. Further, we evaluate this framework in Mumbai first because its high prevalence of informal settlements and sharp contrast against formal urban fabric paired with established reference boundaries provide a strong testbed for ranking relative morphological extremes.

An important consideration is that urban morphology is inherently relative: what constitutes unusually dense development in one
city may be commonplace in another. We therefore shift from
absolute threshold-based detection towards identifying relative morphological extremes within each city's built environment.
Rather than treating informal settlement detection as a purely
data-driven classification problem, we emphasize physically
motivated mathematical formulations that allow practitioners
to understand not only where candidate settlements are detected,
but also why they are detected. The objective is to develop
an interpretable spatial screening framework that can guide
field investigations even in cities where reliable settlement
maps are unavailable.


\section{Challenges in Informal Settlement Detection}
\label{sec:slum-issues-remedy}

Before detecting slums, we must decide what we mean by a slum. UN-Habitat defines slum households through a lack of adequate water, sanitation, living space, durable housing or secure tenure \cite{UNHabitat2021}. In practice, however, the way slums are identified varies across Indian states and local authorities \cite{Montana2016,Nolan2015}. Their physical appearance also differs between cities and even within the same city \cite{Kohli2012,Taubenbck2018}. Dharavi, for example, can help us understand one settlement pattern, but that pattern cannot represent every slum. Furthermore, building patterns alone cannot tell us whether residents have adequate services or secure tenure \cite{Abascal2022Domains}, meaning morphological metrics inherently risk conflating informal slums with dense, legal historic cores (such as traditional bazaars or \textit{gaothans}) that share similar spatial footprints.

These differences make it difficult to choose a detection rule that works everywhere. Kuffer et al. use an Unplanned Settlement Index above $0.5$ to identify unplanned areas \cite{Kuffer2014}. In Pune, Kohli et al. use rules that include built-up cover above $50\%$ and vegetation below $30\%$ \cite{Kohli2016Pune}. Both studies explain their choices. The difficulty is that a threshold suitable for one city may not work equally well in another.

Reference data also influence satellite-based methods. Peng et al. develop spectral indices from Sentinel-2 imagery and use manually selected samples to determine their thresholds. Their random-forest method learns from labelled data and is therefore supervised \cite{Peng2023}. Using reference data only to check a completed prediction is fundamentally different: it keeps the detection method unsupervised and avoids overfitting to the training city.

In this work, we propose a simple way to eliminate the dependence on fixed cross-city thresholds and labeled training data. We first isolate eligible urban grid cells by masking out undeveloped terrain and water bodies. Next, we calculate a score from the building patterns in each eligible cell. Higher scores indicate a stronger presence of the features described in the next section. We then rank the cells within each city and select the highest-scoring fractions (e.g., the top $10\%$ or $20\%$) for comparison with government slum maps. This allows the numerical score cutoff to adapt to the city’s unique baseline density while keeping the selection procedure the same.

These percentages refer strictly to the eligible urban cells included in the analysis, and do not assume that slums occupy a fixed percentage of every city. Population, household, and land-area shares are different quantities; for example, the 2011 Census reports that $41.3\%$ of households in Greater Mumbai lived in slums \cite{ORGI2011Slum}. We recognize that substituting a numerical threshold with a fixed percentage introduces its own boundary conditions: in highly planned cities, a top-$20\%$ rule will inevitably capture false positives, while in heavily informal cities, it caps maximum recall. 


Rather than treating informal settlement detection as a rigid
binary classification problem, our approach reformulates it as
a spatial ranking problem, where each grid cell is evaluated
relative to the morphological distribution of its city. This
provides flexibility in selecting candidate settlements according
to the objectives and resources of urban planners. In cities
where reliable settlement maps are unavailable, a restrictive
selection fraction, such as the top $5\%$, can prioritize areas
exhibiting the strongest morphological characteristics associated
with informal settlements, while broader selection fractions
can support more comprehensive screening. Importantly, improvements in the morphological score translate
into improvements in the quality of this ranking rather than
an increase in the number of predicted settlements. The proposed
framework therefore enables progressive refinement of detection
through physically meaningful information while maintaining
a controlled spatial screening budget. This makes it particularly
suited to data-scarce urban environments, where it can guide
targeted field investigations without requiring labelled training
data.

\section{2D Information based Slum Detection}


As established in the previous section, our unsupervised ranking framework relies on measuring the physical layout of buildings within each grid cell. To make this operational, we must define exactly what constitutes a "slum-like" morphological deviation and translate it into a calculable metric. 

\begin{figure}[htbp]
    \centering
    \includegraphics[width=\linewidth]{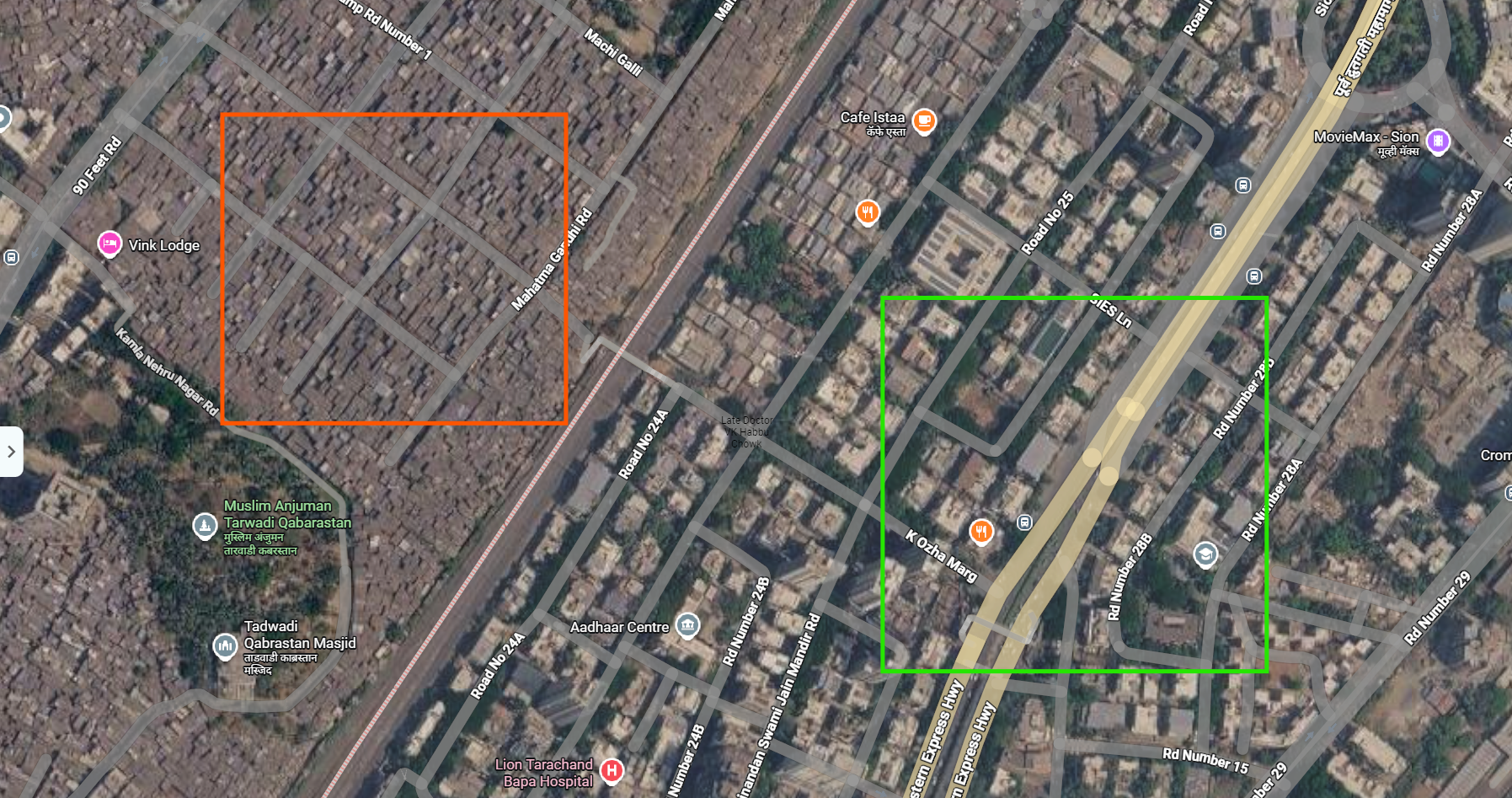}
    \caption{Contrasting building morphologies in the Sion--Dharavi region: numerous small, closely spaced buildings in Dharavi and fewer, larger buildings in the planned areas of Sion.}
    \label{fig:sion-dharavi-morphology}
\end{figure}

Urban land constraints and lack of formal planning inevitably drive informal settlements toward extreme densification. Figure~\ref{fig:sion-dharavi-morphology} illustrates this spatial reality by contrasting the building morphologies of two adjacent neighborhoods: the informal settlement of Dharavi and the planned district of Sion. Dharavi is characterized by a hyper-dense aggregation of small, closely spaced structures. In contrast, the planned areas in Sion exhibit regular, geometrically uniform layouts with fewer, substantially larger buildings.

To capture this dichotomy without relying on opaque machine learning features, we propose a simple, highly interpretable \textit{Grid Score}. The core logic is intuitive: a grid cell representing an informal settlement will have a very high building density paired with a very small typical house size. Therefore, the score is directly proportional to the building count and inversely proportional to the building footprint area. For a given grid cell $g$, the score is defined as:

\begin{equation}
    S_g = \frac{N_g}{\widetilde{A}_g},
    \label{eq:grid_score}
\end{equation}

where \(N_g\) is the total building count in grid \(g\), and \(\widetilde{A}_g\) is the median building footprint area (in square meters) within that grid. 

This straightforward division naturally separates formal and informal morphologies. Consider a practical example comparing two grid cells of equal area. Cell A, located in a planned residential zone, contains 10 large apartment blocks with a median footprint of $400\,\mathrm{m}^2$. Its Grid Score evaluates to $10 / 400 = 0.025$. Cell B, located in an informal settlement, contains 100 makeshift homes with a median footprint of just $20\,\mathrm{m}^2$. Its Grid Score evaluates to $100 / 20 = 5.0$. By amplifying the score when building counts rise and footprint sizes shrink, the formula effortlessly flags candidate slums.

Crucially, we use the median footprint area (\(\widetilde{A}_g\)) rather than the arithmetic mean to represent central tendency. Informal settlements are organically developed and often highly heterogeneous; a single large warehouse, factory, or community hall located inside a dense slum could heavily skew the mean area upward, artificially deflating the cell's score. The median is inherently robust against such extreme spatial outliers, ensuring that the denominator faithfully represents the typical residential structure in the grid.

The modified Grid Score (or Entropic Grid Score (EGS)) extends the conventional grid metric by incorporating footprint coverage and building-size entropy to improve the identification of candidate informal settlements. The modified raw score is defined as

\begin{equation}
\boxed{
S_{\mathrm{raw}} =
\frac{d_{\mathrm{ha}}\sqrt{c}\left(1+fH\right)}
{a+1}
}
\end{equation}

where $d_{\mathrm{ha}}$ denotes building density per hectare, $c$ represents the proportion of land covered by building footprints, $H$ is the normalized Shannon entropy of the building footprint size distribution, $f$ is a weighting coefficient controlling the contribution of entropy to the raw score, and $a$ is the median building footprint area in $\mathrm{m}^2$. The factor $(1+fH)$ allows morphological diversity to increase the score according to the selected entropy weighting coefficient.

Footprint coverage ($c$) is incorporated into the EGS to distinguish genuinely dense settlements from sparsely built areas containing isolated small structures. Without this factor, rural areas with a few small buildings may receive artificially high scores because the metric primarily considers building density and median footprint area. Coverage is defined as the ratio of the total building footprint area to the available land area:

\begin{equation}
c=\frac{\sum_{i=1}^{N} A_i}{A_{\mathrm{land}}}.
\end{equation}

For example, a $1\,\mathrm{ha}$ agricultural field containing a single $15\,\mathrm{m}^2$ shed has $c=0.0015$, whereas a densely built settlement with $49\%$ ground coverage has $c=0.49$. Incorporating coverage therefore suppresses false positives in sparsely built areas.

The square root of coverage, $\sqrt{c}$, is used instead of $c$ to moderate this penalty. Since $\sqrt{c}>c$ for $0<c<1$, it preserves a greater proportion of the score in densely built settlements, where alleys, drainage channels, and open spaces reduce total roof coverage. For the agricultural field, $\sqrt{0.0015}\approx0.039$, while for the dense settlement, $\sqrt{0.49}=0.7$. Thus, the square-root transformation strongly penalizes sparse development while retaining sensitivity to compact settlements with incomplete ground coverage.

Building-size entropy ($H$) is incorporated as a morphological diversity indicator to help distinguish heterogeneous settlement patterns from relatively uniform planned developments. It is calculated using normalized Shannon entropy:

\begin{equation}
H=-\frac{\sum_{k=1}^{K}p_k\ln p_k}{\ln K}
\end{equation}

where $p_k$ denotes the proportion of buildings belonging to footprint-size class $k$, and $K>1$ is the number of classes. The entropy contribution is controlled by the weighting coefficient $f$ in the factor $(1+fH)$, allowing morphological diversity to influence the Modified Inverse Grid Score without dominating the density and coverage components. Experimental evaluation indicates that excessively large values of $f$ can distort the resulting scores by overemphasizing building-size variability. Therefore, a range of $f=0.20$--$0.30$ is considered a suitable empirical range, while values between $0.15$ and $0.50$ may be explored during sensitivity analysis. The final value should be selected through validation against reference settlement data.

Together, these components address two key limitations of the conventional metric: false positives in sparsely built land and limited differentiation between uniform planned housing and morphologically heterogeneous settlements. The additive constant in the denominator also reduces numerical instability associated with very small footprint areas.

\section{Building Height Based Slum Detection}

Dense building footprints alone can resemble both informal settlements and formal residential or commercial areas. Height adds a complementary signal: many informal settlements contain closely packed, low-rise structures, whereas dense formal developments can extend vertically. For each nonempty grid cell $g$, we define a height-adjusted density:
\begin{equation}
    z_g = \frac{d_{\mathrm{ha},g}}{h_g},
    \label{eq:height_density}
\end{equation}
where $d_{\mathrm{ha},g}$ is building density per hectare. Each Open Buildings~\cite{Sirko2021} footprint is overlaid with the OpenTemporal~\cite{Sirko2023} raster, and its height is calculated as the average of the $h_{50}$ through $h_{90}$ percentiles. The cell height $h_g$ is the median of the valid, positive heights of footprints whose centroids lie within cell $g$. Missing cell heights are replaced by the median observed cell height at the same resolution. Thus, equally dense cells receive a higher height-adjusted density when their buildings are shorter.

Because $z_g$ and the raw Modified Grid Score have different units and distributions, direct aggregation could give disproportionate weight to the component with the larger numerical scale. We therefore map the empirical rank of $z_g$ to the raw score distribution. Let $S_{\mathrm{raw},g}$ denote the raw Modified Grid Score for cell $g$, and let $n$ be the number of eligible cells. Using average ranks for ties, we calculate
\begin{equation}
    p_g = \frac{\operatorname{rank}(z_g)-1}{n-1},
    \qquad T_g = Q_{S_{\mathrm{raw}}}(p_g),
    \label{eq:height_quantile}
\end{equation}
where $Q_{S_{\mathrm{raw}}}$ is the empirical quantile function of $S_{\mathrm{raw}}$, evaluated by interpolation. For a single eligible cell, $p_g=0.5$. The mapping is computed separately for each resolution and analysis population; ties can prevent the mapped distribution from matching $S_{\mathrm{raw}}$ exactly. The monotonic mapping preserves the ordering of height-adjusted density while aligning its scale with the score. At equal building density, shorter buildings produce a higher $z_g$ and hence a higher or equal $T_g$.

Because both components are now on a comparable scale, we can treat $S_{\mathrm{raw},g}$ and $T_g$ as a two-dimensional vector $\mathbf{v}_g = [S_{\mathrm{raw},g},\, T_g]$ and compute its magnitude using the Euclidean norm:
\begin{equation}
    N_g = \sqrt{S_{\mathrm{raw},g}^2 + T_g^2}.
    \label{eq:height_norm}
\end{equation}
For a fixed $S_{\mathrm{raw},g}$, a higher $T_g$ increases $N_g$: when $T_g=S_{\mathrm{raw},g}$, the combined score is $\sqrt{2}S_{\mathrm{raw},g}$, while $T_g=0$ leaves it unchanged. Thus, height acts as a relative penalty rather than an absolute reduction in score: among cells with similar footprint scores and densities, taller buildings receive less reinforcement and can rank below shorter buildings. Cells are ranked by $N_g$, and the top $10\%$ or $20\%$ of eligible nonempty cells are selected. For a selection fraction $q$, exactly $\lceil qn\rceil$ cells are retained, with grid ID breaking score ties; the score of the last selected cell is the cutoff. The cutoff therefore adapts to the score distribution at each resolution.

The combined ranking can improve precision by down-ranking tall, dense formal residential and commercial areas, while promoting dense, low-rise settlements that the footprint score alone may miss can improve recall. Height is only an indirect proxy for affluence, however: low-rise markets may remain false positives, and taller informal buildings may be missed. Height coverage and the resolution of the source data also limit interpretation.

\section{Results and Ground Truth Comparison}

\subsection{Grid Score}
\label{subsec:grid-score-results}

We evaluate the baseline Grid Score across Mumbai at $50~\text{m}$, $100~\text{m}$, and $200~\text{m}$ grid resolutions by selecting the top $20\%$ highest-scoring eligible cells without reference labels. Predictions are validated against the 2016 Mumbai Slum Rehabilitation Authority (SRA) boundary dataset, compiled via the Urban Management Division of the National Informatics Centre \cite{sra_umd_nic_in} and retrieved from the open urban boundary archive~\cite{sra_mumbai_slums_2016}. A cell is labeled ground-truth positive if SRA polygons cover at least $10\%$ of its area.


We assess the agreement between the predicted settlements and
the SRA reference boundaries using precision, recall, $\mathrm{F}_1$-score,
and Intersection over Union (IoU). Precision measures the
proportion of predicted cells that coincide with the reference,
whereas recall measures the proportion of reference cells
recovered by the prediction. The $\mathrm{F}_1$-score, being
the harmonic mean of precision and recall, accounts for both
quantities simultaneously. The IoU, defined as

\begin{equation}
    \mathrm{IoU} =
    \frac{\mathrm{TP}}{\mathrm{TP}+\mathrm{FP}+\mathrm{FN}},
\end{equation}

measures the extent of overlap between the predicted and
reference sets. Unlike overall accuracy, these measures do
not depend on the number of true negatives and are therefore
more informative when non-slum cells constitute the majority
of the study area.

\begin{figure*}
    \centering
    \includegraphics[width=0.95\textwidth]{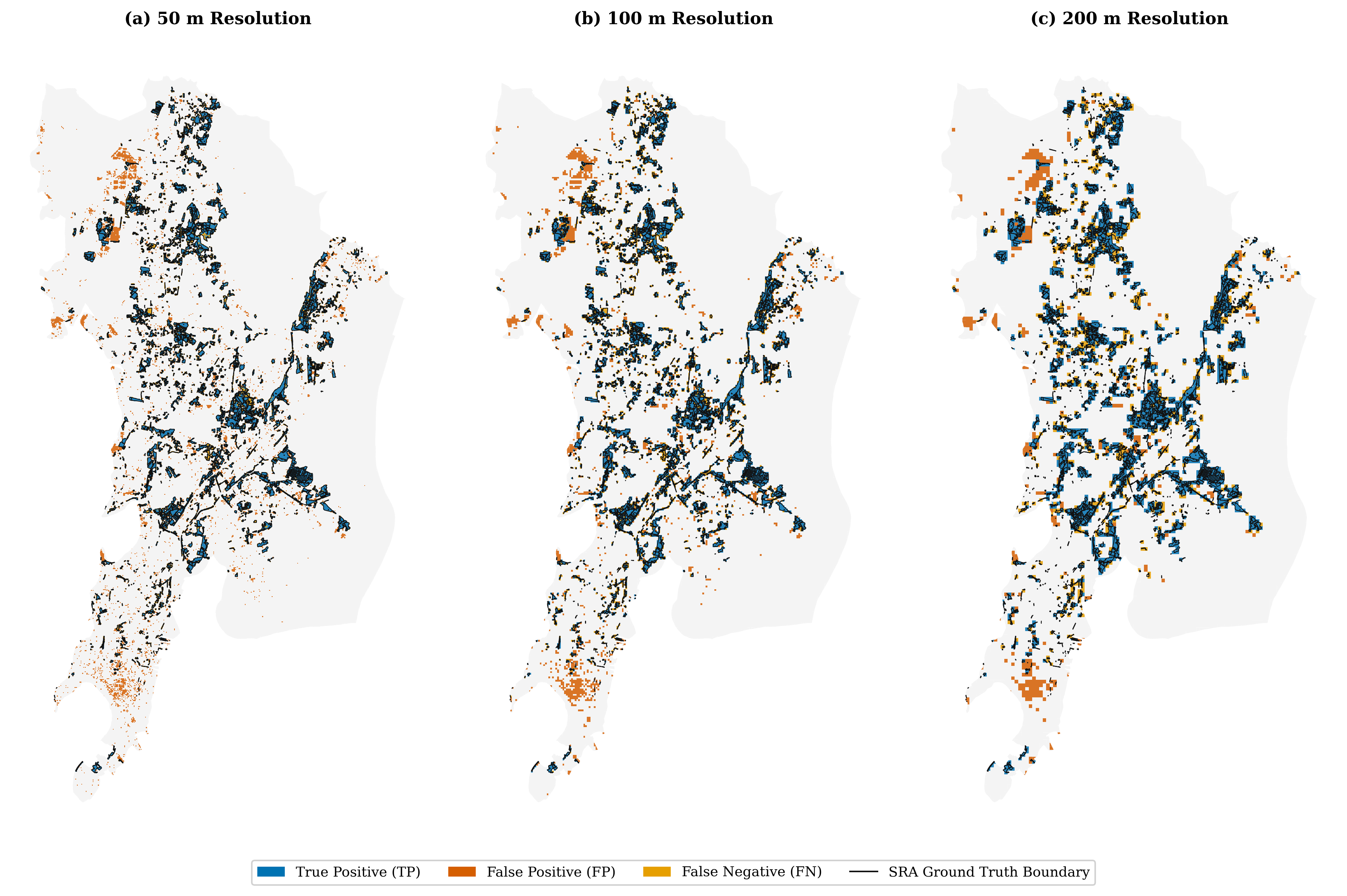}
    \caption{Grid-level comparison of top-20\% morphology predictions with the SRA reference. True positives, false positives, and false negatives are shown for each resolution.}
    \label{fig:sra-confusion-multiscale}
\end{figure*}

As shown in Table~\ref{tab:raw-grid-score-performance}, the baseline Grid Score captures $63.6\%$--$71.5\%$ of SRA cells across scales and improves steadily with coarsening, rising from an $\mathrm{IoU}$ of $0.496$ at $50~\text{m}$ to $0.617$ at $200~\text{m}$ (see also Figure~\ref{fig:sra-confusion-multiscale}). While finer grids remain more prone to boundary mismatch and false positives, later sections address these gaps through entropy-weighted coverage and 3D height fusion. Practically, its label-free simplicity and strong coarse-grid agreement make it a lightweight, fast-to-compute baseline for large-scale screening and early product iterations.


\subsection{3D Height Fusion and Benchmarks}
\label{subsec:egs-height-comparison}

Building on the baseline Grid Score (Table~\ref{tab:raw-grid-score-performance}), the 2D Modified (Entropic) Grid Score ($f=0.30$) improves performance at finer scales when evaluating the top $20\%$ ranked cells against the 2016 SRA reference~\cite{sra_mumbai_slums_2016} (Table~\ref{tab:primary_grid_metrics}). At $50~\text{m}$, recall rises from $63.6\%$ to $66.2\%$ and IoU from $0.496$ to $0.527$, with steady gains at $100~\text{m}$ ($\text{IoU} = 0.580$ vs.\ $0.568$) and comparable performance at $200~\text{m}$ ($\text{IoU} = 0.615$ vs.\ $0.617$). Incorporating 3D building height via quantile-matched Euclidean fusion (Table~\ref{tab:height-norm-metrics}) yields further gains across all resolutions, lifting IoU and recall to $0.555$ ($68.5\%$) at $50~\text{m}$, $0.606$ ($72.8\%$) at $100~\text{m}$, and $0.636$ ($72.9\%$) at $200~\text{m}$, thus confirming that vertical structure effectively down-ranks tall formal developments while elevating low-rise informal clusters.

Compared to the Mumbai Sentinel-2 benchmarks of Peng et al.~\cite{Peng2023} on a $10~\text{m}$ grid (thresholding: $58.38\%$ recall, $0.4389$ IoU; supervised ML: $82.50\%$ recall, $0.5445$ IoU), both our 2D entropic and 3D height-fused scores substantially outperform spectral thresholding across all scales. Although the supervised approach of Peng et al. achieves
higher recall ($82.50\%$), our unsupervised 3D height-fused
score achieves a stronger balance between precision and
recall, yielding higher reported IoU at all three evaluated
grid resolutions ($0.555$--$0.636$). Notably, both recall
and IoU exceed those of spectral thresholding across all
three scales. These results highlight the effectiveness of
physically interpretable building morphology in achieving
competitive settlement detection without supervised model
training.





\begin{table*}[tp]
    \centering
    \caption{Classification performance of baseline grid score across grid resolutions.}
    \label{tab:raw-grid-score-performance}
    \resizebox{\textwidth}{!}{%
    \begin{tabular}{rrrrrrrrrrr}
        \toprule
        Grid Resolution ($m$) & Predicted & Ground Truth & TP & FP & FN & Precision & Recall & $\text{F}_1$-Score & IoU & Accuracy \\
        \midrule
        50 & 19,292 & 21,002 & 13,351 & 5,941 & 7,651 & 0.692 & 0.636 & 0.663 & 0.496 & 0.933 \\
        100 & 6,036 & 6,502 & 4,541 & 1,495 & 1,961 & 0.752 & 0.698 & 0.724 & 0.568 & 0.932 \\
        200 & 1,742 & 1,994 & 1,426 & 316 & 568 & 0.819 & 0.715 & 0.763 & 0.617 & 0.932 \\
        \bottomrule
    \end{tabular}%
    }

    \par\medskip
    \caption{Modified Grid Score predictions (top 20\%, $f=0.30$) against SRA ground truth in Mumbai. A cell is SRA-positive if SRA-mapped slum polygons cover at least 10\% of its area.}
    \label{tab:primary_grid_metrics}
    \resizebox{\textwidth}{!}{%
    \begin{tabular}{rrrrrrrrrrr}
        \toprule
        Grid Resolution ($m$) & Predicted & Ground Truth & TP & FP & FN & Precision & Recall & $\text{F}_1$-Score & IoU & Accuracy \\
        \midrule
        50 & 19,292 & 21,002 & 13,901 & 5,391 & 7,101 & 0.721 & 0.662 & 0.690 & 0.527 & 0.938 \\
        100 & 6,036 & 6,502 & 4,602 & 1,434 & 1,900 & 0.762 & 0.708 & 0.734 & 0.580 & 0.935 \\
        200 & 1,742 & 1,994 & 1,423 & 319 & 571 & 0.817 & 0.714 & 0.762 & 0.615 & 0.931 \\
        \bottomrule
    \end{tabular}%
    }

    \par\medskip
    \caption{Height-adjusted density and Euclidean score fusion predictions (top 20\%) against SRA ground truth.}
    \label{tab:height-norm-metrics}
    \resizebox{\textwidth}{!}{%
    \begin{tabular}{rrrrrrrrrrr}
        \toprule
        Grid Resolution ($m$) & Predicted & Ground Truth & TP & FP & FN & Precision & Recall & $\text{F}_1$-Score & IoU & Accuracy \\
        \midrule
        50 & 19,292 & 21,002 & 14,378 & 4,914 & 6,624 & 0.7453 & 0.6846 & 0.7137 & 0.5548 & 0.9428 \\
        100 & 6,036 & 6,502 & 4,732 & 1,304 & 1,770 & 0.7840 & 0.7278 & 0.7548 & 0.6062 & 0.9396 \\
        200 & 1,742 & 1,994 & 1,453 & 289 & 541 & 0.8341 & 0.7287 & 0.7778 & 0.6364 & 0.9360 \\
        \bottomrule
    \end{tabular}%
    }
\end{table*}

\subsection{Slum Detection via Unsupervised Machine Learning}
\begin{figure*}
    \centering
    \begin{subfigure}[t]{0.48\textwidth}
        \centering
        \includegraphics[width=\linewidth,height=0.28\textheight,keepaspectratio]{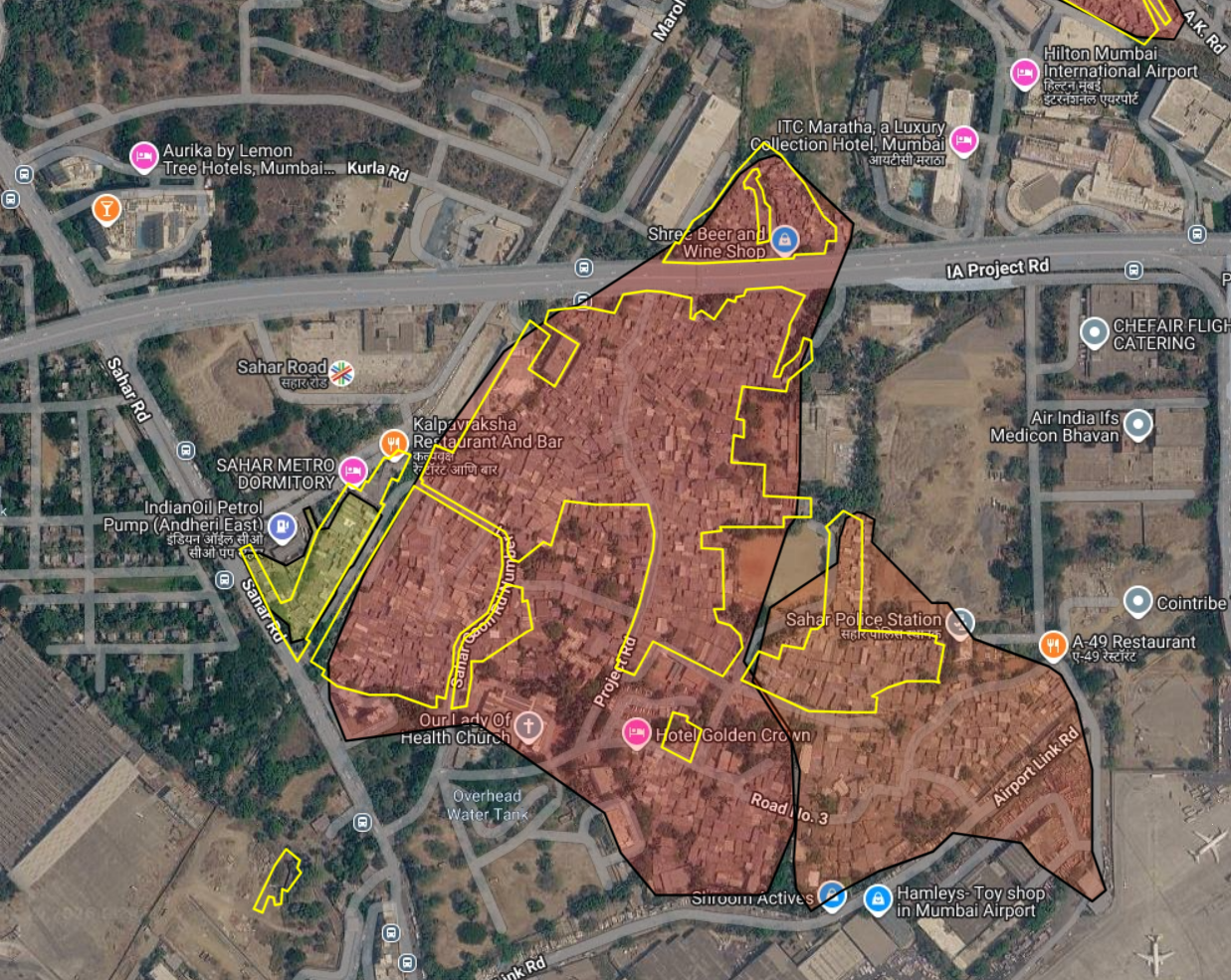}
        \caption{Near the airport.}
    \end{subfigure}\hfill
    \begin{subfigure}[t]{0.48\textwidth}
        \centering
        \includegraphics[width=\linewidth,height=0.28\textheight,keepaspectratio]{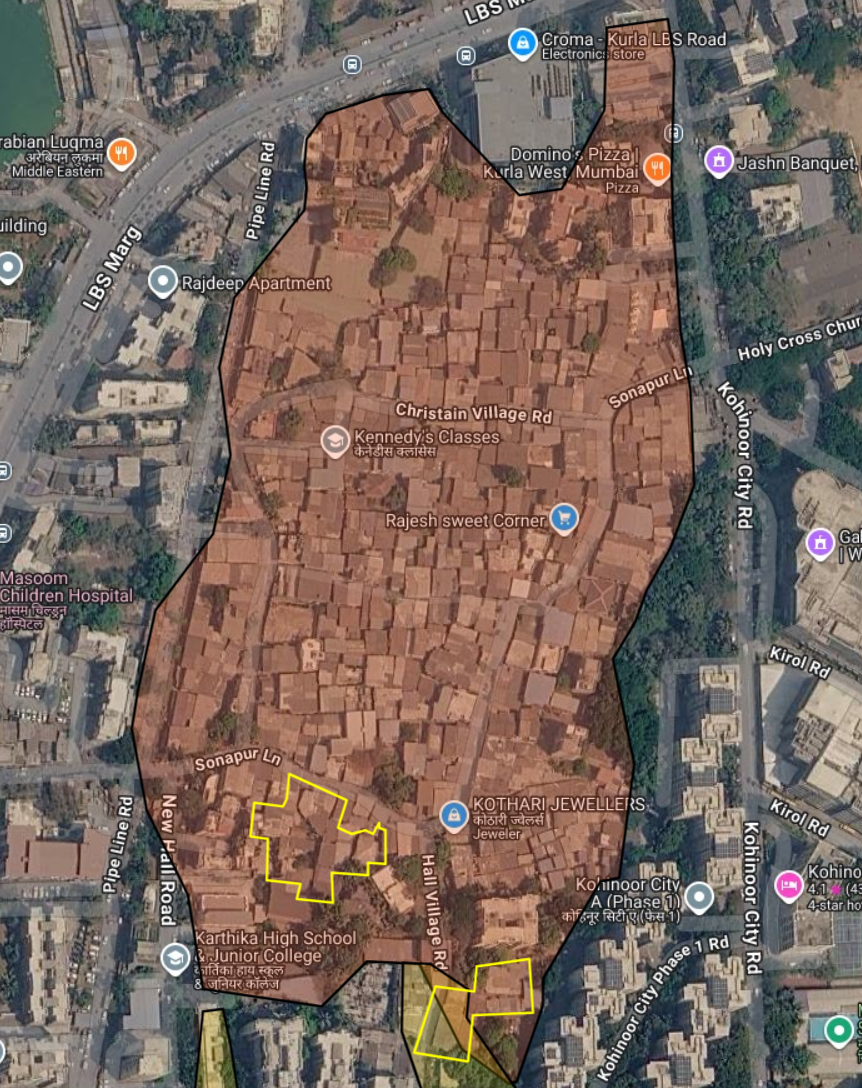}
        \caption{Sonapur Lane.}
    \end{subfigure}

    \medskip

    \begin{subfigure}[t]{0.48\textwidth}
        \centering
        \includegraphics[width=\linewidth,height=0.28\textheight,keepaspectratio]{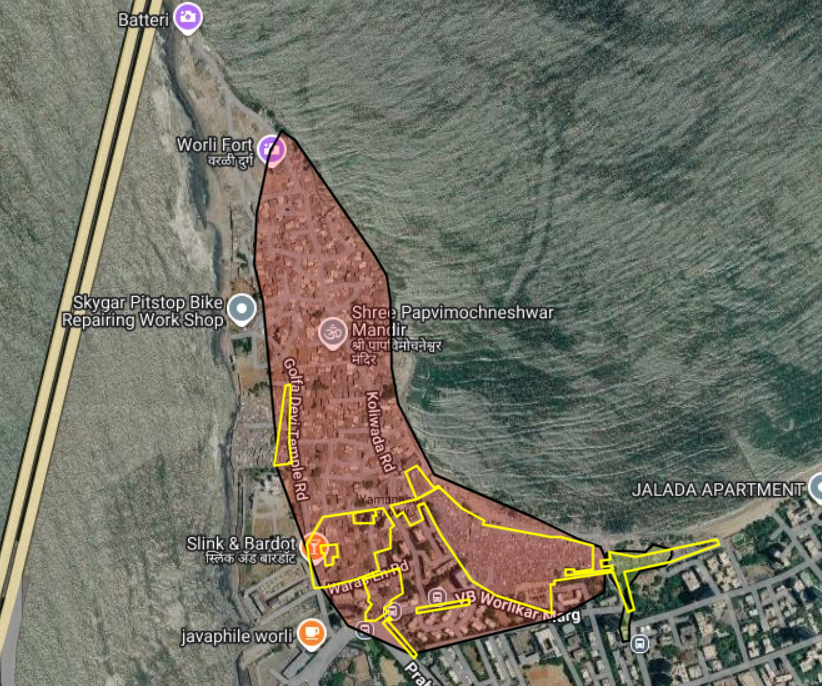}
        \caption{Worli.}
    \end{subfigure}\hfill
    \begin{subfigure}[t]{0.48\textwidth}
        \centering
        \includegraphics[width=\linewidth,height=0.28\textheight,keepaspectratio]{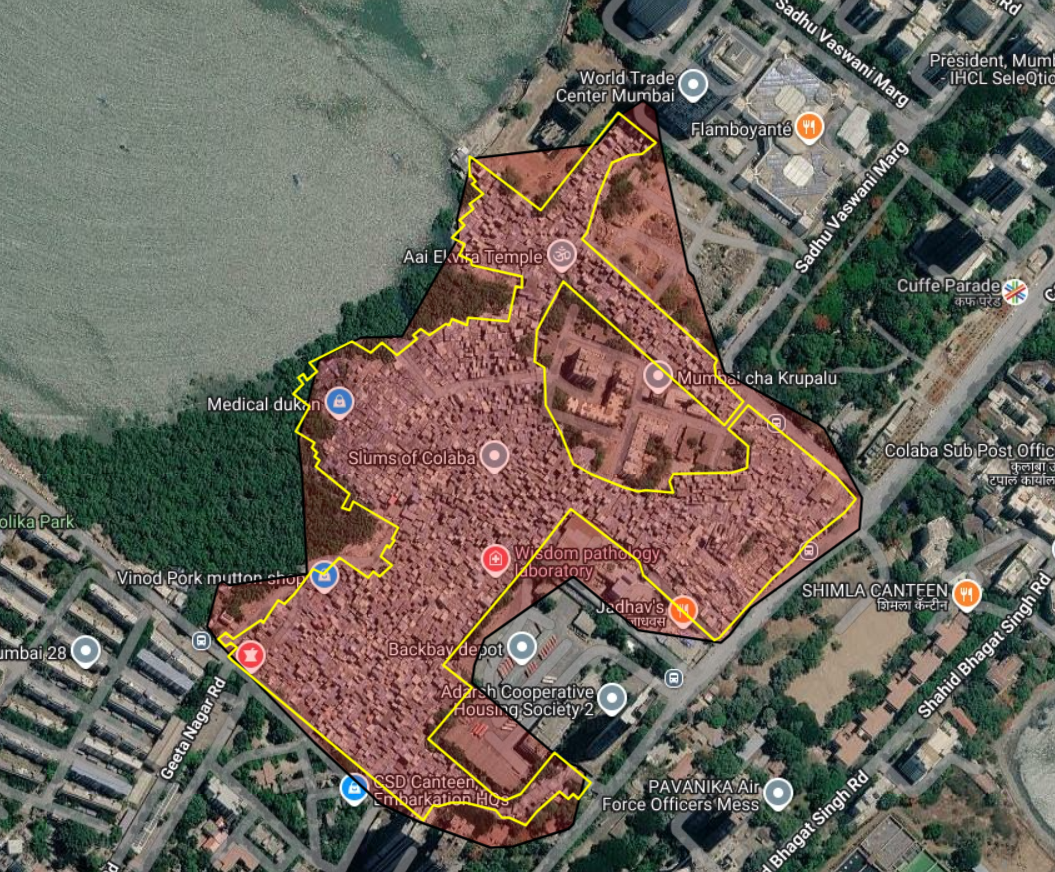}
        \caption{Slums of Colaba.}
    \end{subfigure}
    \caption{Comparison of DBSCAN-generated settlement boundaries (black) with Mumbai SRA boundaries (yellow) across four locations, highlighting additional potential informal settlements identified by DBSCAN that are absent from the SRA dataset.}
    \label{fig:dbscan-sra-comparison}
\end{figure*}

We investigate an unsupervised learning approach, Density-Based Spatial Clustering of Applications with Noise (DBSCAN)~\cite{Ester1996}, to delineate informal settlement boundaries without relying on SRA ground truth. The method operates directly on building footprint centroids paired with the Grid Score developed earlier. This approach detects slum areas absent from official SRA registries, such as slum pockets in Worli, as visually validated by accompanying satellite imagery (Figure~\ref{fig:dbscan-sra-comparison}). Building on the morphological contrast between small, closely spaced structures in Dharavi and larger, widely spaced buildings in Sion (Figure~\ref{fig:sion-dharavi-morphology}), DBSCAN links locally dense groups of footprint centroids without prescribing their shape or requiring neighborhood labels. Because DBSCAN does not consider building size, we score each cluster using its building count and median footprint area, favoring clusters of many small buildings over equally numerous clusters of larger buildings for comparison with the Mumbai Slum Rehabilitation Authority reference map.

We measured centroid separation using haversine distance and selected a neighborhood radius of $\varepsilon=11\,\mathrm{m}$ and a minimum count of $\mathrm{MinPts}=5$ through iterative visual inspection in Mumbai. A centroid qualified as a core point if its neighborhood contained at least five centroids, including itself. DBSCAN linked neighboring core points and assigned nearby non-core points to the resulting clusters; centroids outside the radius of every core point were treated as noise. To delineate each cluster, we applied unary union to its member centroids and computed a concave hull of the resulting point set. The hull thus represents the extent of the clustered building centers, not the outer edges of their footprints.

For scoring, each cluster $C$ served the same role as a grid cell: it defined which buildings contributed to the count $N_C$ and the median footprint area $\widetilde{A}_C$. We calculated the median from the original footprint polygons, not from the hull. Applying Equation~\ref{eq:grid_score} to these members gives $N_C/\widetilde{A}_C$. For filtering, we used its reciprocal, $Q_C=\widetilde{A}_C/N_C$, so that a lower score favors clusters with more buildings at a given median area, or smaller buildings at a given count. Because clusters vary in extent, $N_C$ measures cluster size rather than density per unit area; DBSCAN imposes the local proximity criterion separately. Visual inspection of the Mumbai clusters informed the cutoff $Q_C\leq 8{,}000$, which retained 1,099 of the 40,073 clusters identified from 1,323,307 footprints as candidate settlements (Table~\ref{tab:dbscan-stages}).

\begin{table}[H]
    \centering
    \caption{Stages of DBSCAN clustering and score-based filtering in Mumbai.}
    \label{tab:dbscan-stages}
    \begin{tabular}{lr}
        \toprule
        Stage & Number \\
        \midrule
        Input building footprints & 1,323,307 \\
        DBSCAN clusters & 40,073 \\
        Retained clusters (score $\leq 8{,}000$) & 1,099 \\
        \bottomrule
    \end{tabular}
\end{table}

Figure~\ref{fig:dbscan-sra-comparison} compares four locations with Mumbai Slum Rehabilitation Authority (SRA) reference boundaries. Black outlines indicate DBSCAN-generated boundaries; yellow outlines indicate SRA boundaries. The examples show both overlaps and differences 

\section{Future Direction}
\label{sec:future-direction}

While 2D and 3D building morphology effectively captures the physical geometry of informal settlements, integrating complementary environmental and economic satellite proxies, specifically Normalized Difference Vegetation Index (NDVI), Land Surface Temperature (LST), and Nighttime Lights (NTL), offers a promising avenue to further reduce false positives in dense, formal historic cores. The systematic alignment of neighborhood socioeconomic status with superior microclimatic and vegetative conditions is widely recognized as the ``Luxury Effect,'' whereby wealthier urban neighborhoods exhibit greater vegetation abundance and biodiversity~\cite{Hope2003}. Similar patterns have been documented across the Global South, where neighborhood wealth correlates with higher species richness~\cite{Chamberlain2019}. Consequently, informal settlements typically exhibit lower NDVI and elevated LST due to tightly packed impervious roofs and minimal canopy cover. Coupling these microclimatic signals with high-resolution NTL imagery (such as SDGSAT-1: 10~m panchromatic, 40~m RGB~\cite{GUO202334}) adds a direct proxy for local economic vitality and civic infrastructure, helping distinguish well-lit formal commercial zones from under-serviced informal clusters.

Beyond multi-modal feature fusion, this approach will be developed further and expanded across developing cities worldwide including other major cities across India (such as Bengaluru and emerging Tier-2/3 municipalities) as well as other rapidly urbanizing regions—to evaluate cross-city transferability across diverse urban morphologies, directly supporting targeted urban planning and infrastructure upgrading. Furthermore, a promising direction lies in linking social dwelling conditions with credit behavior specifically, examining how neighborhood morphology and environmental proxies correlate with household financial resilience and loan delinquency. Leveraging these transparent spatial indicators can strengthen inclusive credit risk assessment alongside urban development initiatives.

\section{Conclusion}

This study demonstrates that informal settlement detection can be effectively reformulated as a problem of relative urban morphology rather than conventional supervised image classification. Through the progressive development of the Grid Score, Entropic Grid Score, and quantile-aligned 3D morphology fusion, we establish a physically interpretable framework that captures the structural characteristics of informal settlements without requiring labelled training data. The incorporation of vertical information consistently improves detection performance across all evaluated spatial resolutions, achieving an IoU of up to $0.636$ and recall of $72.9\%$. Notably, the unsupervised 3D morphology-based approach achieves
higher reported IoU than existing supervised Sentinel-2
benchmarks. While the evaluation resolutions differ, this
distinction reflects the underlying nature of the two
methodologies: spectral approaches operate at the pixel level,
whereas morphological approaches characterize collective
building patterns at the neighborhood scale. Coarser grids
are therefore more physically meaningful for capturing
settlement morphology, as they aggregate sufficient buildings
to characterize density, footprint diversity, and vertical
structure. Although spatial aggregation may partly contribute
to higher IoU, the consistent improvements across all evaluated resolutions demonstrate the value of incorporating 3D structural information without requiring labelled training data.

The principal contribution of this work lies not merely in its detection performance, but in establishing an interpretable, computationally lightweight, and city-adaptive framework for settlement mapping in data-scarce environments and naturally extensible in future work to diverse urban contexts worldwide. By replacing fixed numerical thresholds with relative morphological ranking, the proposed approach provides a foundation for deployment across diverse urban landscapes without dependence on locally labelled training datasets. While morphology alone cannot fully capture socioeconomic deprivation or distinguish all informal settlements from structurally similar formal neighborhoods, integrating environmental and economic satellite proxies offers a promising avenue for further refinement. Ultimately, this research positions building morphology as a powerful foundation for scalable urban intelligence, supporting targeted field surveys, infrastructure planning, poverty alleviation, and financial inclusion in rapidly urbanizing regions.

\printbibliography

@techreport{un-secretary-general-2017-sdg,
  author      = {{United Nations Secretary-General}},
  title       = {Progress towards the {Sustainable Development Goals}: Report of the {Secretary-General}},
  institution = {United Nations},
  address     = {New York, USA},
  number      = {E/2017/66},
  year        = {2017},
  month       = may,
  url         = {https://coilink.org/20.500.12592/1c8wxv},
  note        = {Accessed 6 November 2026. COI: 20.500.12592/1c8wxv}
}

@article{Baud2008,
  title = {Mapping urban poverty for local governance in an Indian mega-city: The case of Delhi},
  volume = {45},
  url = {https://doi.org/10.1177/0042098008090679},
  DOI = {10.1177/0042098008090679},
  number = {7},
  journal = {Urban Studies},
  author = {Baud, Isa and Sridharan, N. and Pfeffer, Karin},
  year = {2008},
  pages = {1385--1412}
}

@article{Kit2012,
  title = {Texture-based identification of urban slums in Hyderabad, India using remote sensing data},
  volume = {32},
  url = {https://doi.org/10.1016/j.apgeog.2011.07.016},
  DOI = {10.1016/j.apgeog.2011.07.016},
  number = {2},
  journal = {Applied Geography},
  author = {Kit, Oleksandr and Lüdeke, Matthias and Reckien, Diana},
  year = {2012},
  pages = {660--667}
}

@article{Kohli2012,
  title = {An ontology of slums for image-based classification},
  volume = {36},
  url = {https://doi.org/10.1016/j.compenvurbsys.2011.11.001},
  DOI = {10.1016/j.compenvurbsys.2011.11.001},
  number = {2},
  journal = {Computers, Environment and Urban Systems},
  author = {Kohli, Divyani and Sliuzas, Richard and Kerle, Norman and Stein, Alfred},
  year = {2012},
  pages = {154--163}
}

@article{Kuffer2014,
  title = {The development of a morphological unplanned settlement index using very-high-resolution ({VHR}) imagery},
  volume = {48},
  url = {https://doi.org/10.1016/j.compenvurbsys.2014.07.012},
  DOI = {10.1016/j.compenvurbsys.2014.07.012},
  journal = {Computers, Environment and Urban Systems},
  author = {Kuffer, Monika and Barros, Joana and Sliuzas, Richard V.},
  year = {2014},
  pages = {138--152}
}

@article{Kohli2016Pune,
  title = {Urban slum detection using texture and spatial metrics derived from satellite imagery},
  volume = {61},
  url = {https://doi.org/10.1080/14498596.2016.1138247},
  DOI = {10.1080/14498596.2016.1138247},
  number = {2},
  journal = {Journal of Spatial Science},
  author = {Kohli, Divyani and Sliuzas, Richard and Stein, Alfred},
  year = {2016},
  pages = {405--426}
}

@article{Mboga2017,
  title = {Detection of informal settlements from {VHR} images using convolutional neural networks},
  volume = {9},
  url = {https://doi.org/10.3390/rs9111106},
  DOI = {10.3390/rs9111106},
  number = {11},
  journal = {Remote Sensing},
  author = {Mboga, Nicholus and Persello, Claudio and Bergado, John Ray and Stein, Alfred},
  year = {2017},
  pages = {1106}
}

@article{Taubenbck2018,
  title = {The morphology of the Arrival City---A global categorization based on literature surveys and remotely sensed data},
  volume = {92},
  url = {https://doi.org/10.1016/j.apgeog.2018.02.002},
  DOI = {10.1016/j.apgeog.2018.02.002},
  journal = {Applied Geography},
  author = {Taubenböck, Hannes and Kraff, Nicolas and Wurm, Michael},
  year = {2018},
  pages = {150--167}
}

@article{Verma2019,
  title = {Transfer learning approach to map urban slums using high and medium resolution satellite imagery},
  volume = {88},
  url = {https://doi.org/10.1016/j.habitatint.2019.04.008},
  DOI = {10.1016/j.habitatint.2019.04.008},
  journal = {Habitat International},
  author = {Verma, Deepank and Jana, Arnab and Ramamritham, Krithi},
  year = {2019},
  pages = {31--43}
}

@article{Wurm2019,
  title = {Semantic segmentation of slums in satellite images using transfer learning on fully convolutional neural networks},
  volume = {150},
  url = {https://doi.org/10.1016/j.isprsjprs.2019.02.006},
  DOI = {10.1016/j.isprsjprs.2019.02.006},
  journal = {ISPRS Journal of Photogrammetry and Remote Sensing},
  author = {Wurm, Michael and Stark, Tobias and Zhu, Xiao Xiang and Weigand, Matthias and Taubenböck, Hannes},
  year = {2019},
  pages = {59--69}
}

@article{Abascal2022Domains,
  title = {{“Domains of deprivation framework”} for mapping slums, informal settlements, and other deprived areas in {LMICs} to improve urban planning and policy: A scoping review},
  volume = {93},
  url = {https://doi.org/10.1016/j.compenvurbsys.2022.101770},
  DOI = {10.1016/j.compenvurbsys.2022.101770},
  journal = {Computers, Environment and Urban Systems},
  author = {Abascal, Angela and Rothwell, Natalie and Shonowo, Adenike and Thomson, Dana R. and Elias, Peter and Elsey, Helen and Yeboah, Godwin and Kuffer, Monika},
  year = {2022},
  pages = {101770}
}

@article{Abascal2022Morph,
  title = {Identifying degrees of deprivation from space using deep learning and morphological spatial analysis of deprived urban areas},
  volume = {95},
  url = {https://doi.org/10.1016/j.compenvurbsys.2022.101820},
  DOI = {10.1016/j.compenvurbsys.2022.101820},
  journal = {Computers, Environment and Urban Systems},
  author = {Abascal, Angela and Rodríguez-Carreño, Ignacio and Vanhuysse, Sabine and Georganos, Stefanos and Sliuzas, Richard and Wolff, Eleonore and Kuffer, Monika},
  year = {2022},
  pages = {101820}
}

@article{Peng2023,
  title = {Mapping slums in Mumbai, India, using {Sentinel-2} imagery: Evaluating composite slum spectral indices ({CSSIs})},
  volume = {15},
  url = {https://doi.org/10.3390/rs15194671},
  DOI = {10.3390/rs15194671},
  number = {19},
  journal = {Remote Sensing},
  author = {Peng, Feifei and Lü, Wei and Hu, Yunfeng and Jiang, Liangcun},
  year = {2023},
  pages = {4671}
}

@article{Lu2024,
  title = {A geoscience-aware network ({GASlumNet}) combining {UNet} and {ConvNeXt} for slum mapping},
  volume = {16},
  url = {https://doi.org/10.3390/rs16020260},
  DOI = {10.3390/rs16020260},
  number = {2},
  journal = {Remote Sensing},
  author = {Lü, Wei and Hu, Yunfeng and Peng, Feifei and Feng, Zhiming and Yang, Yanzhao},
  year = {2024},
  pages = {260}
}

@article{Bettencourt2025,
  title = {Infrastructure deficits and informal settlements in sub-Saharan Africa},
  volume = {645},
  url = {https://doi.org/10.1038/s41586-025-09465-2},
  DOI = {10.1038/s41586-025-09465-2},
  number = {8080},
  journal = {Nature},
  author = {Bettencourt, Luís M. A.},
  year = {2025},
  pages = {399--406}
}

@article{Hafner2025,
  title = {Towards an indicator-based morphological informality model for sub-Saharan Africa using open building footprint and road data (version 1)},
  volume = {XLVIII-M-7-2025},
  url = {https://doi.org/10.5194/isprs-archives-XLVIII-M-7-2025-221-2025},
  DOI = {10.5194/isprs-archives-XLVIII-M-7-2025-221-2025},
  journal = {The International Archives of the Photogrammetry, Remote Sensing and Spatial Information Sciences},
  author = {Hafner, Sebastian and Zhao, Qunshan and Abascal, Angela and de Paulo, Manuella Comerio and Tregonning, Grant and Middleton, Alexandra and Shonowo, Adenike and Kuffer, Monika and Engstrom, Ryan and Thomson, Dana R.},
  year = {2025},
  pages = {221--227}
}

@inproceedings{Lee2025Slum,
  title = {Slum detection beyond labels: A decade of poverty mapping using satellite imagery and minimal ground truth data},
  url = {https://doi.org/10.1145/3748699.3749772},
  DOI = {10.1145/3748699.3749772},
  booktitle = {Proceedings of the 2025 International Conference on Information Technology for Social Good},
  publisher = {Association for Computing Machinery},
  author = {Lee, Sumin and Park, Sungwon and Yang, Jeasurk and Lee, Dongman and Kim, Jihee and Cha, Meeyoung},
  year = {2025},
  pages = {41--46}
}

@article{Nascimento2025,
  title = {Identifying slum areas: A multidimensional analysis leveraging with explanatory machine learning techniques},
  volume = {131},
  url = {https://doi.org/10.1016/j.scs.2025.106645},
  DOI = {10.1016/j.scs.2025.106645},
  journal = {Sustainable Cities and Society},
  author = {do Nascimento, Giovanni Attina and Giannotti, Mariana and Regueira, Tiago Andrade and Tomasiello, Diego Bogado},
  year = {2025},
  pages = {106645}
}

@article{Yang2026,
  title = {A transferable and interpretable approach to slum mapping using building morphometrics and optical imagery},
  url = {https://doi.org/10.1080/15481603.2026.2649308},
  DOI = {10.1080/15481603.2026.2649308},
  journal = {GIScience \& Remote Sensing},
  author = {Yang, Hang and Jimmy, Eunice N. and Verburg, Peter H. and Kuffer, Monika and Levering, Alex and van Vliet, Jasper},
  year = {2026}
}

@online{MaharashtraGazetteer,
  author = {{Government of Maharashtra}},
  title = {Maharashtra State Gazetteers: Greater Bombay District},
  url = {https://gazetteers.maharashtra.gov.in/cultural.maharashtra.gov.in/english/gazetteer/greater_bombay/othersocial.html}
}

@article{Nolan2015,
  title = {Slum Definitions in Urban India: Implications for the Measurement of Health Inequalities},
  volume = {41},
  ISSN = {1728-4457},
  url = {http://dx.doi.org/10.1111/j.1728-4457.2015.00026.x},
  DOI = {10.1111/j.1728-4457.2015.00026.x},
  number = {1},
  journal = {Population and Development Review},
  publisher = {Wiley},
  author = {Nolan,  Laura B.},
  year = {2015},
  month = Mar,
  pages = {59–84}
}

@article{Montana2016,
  title = {Using satellite data to delineate slum and non-slum sample domains for an urban population survey in Uttar Pradesh, India},
  volume = {4},
  url = {https://doi.org/10.1007/s40980-015-0007-z},
  DOI = {10.1007/s40980-015-0007-z},
  number = {1},
  journal = {Spatial Demography},
  author = {Montana, Livia and Lance, Peter M. and Mankoff, Chris and Speizer, Ilene S. and Guilkey, David},
  year = {2016},
  pages = {1--16}
}

@techreport{UNHabitat2021,
  author = {{United Nations Human Settlements Programme (UN-Habitat)}},
  title = {{SDG} indicator metadata: Indicator 11.1.1---Proportion of urban population living in slums, informal settlements or inadequate housing},
  institution = {United Nations Statistics Division},
  year = {2021},
  url = {https://unstats.un.org/sdgs/metadata/files/Metadata-11-01-01.pdf},
  urldate = {2026-11-16},
  note = {Metadata last updated 20 December 2021}
}

@online{ORGI2011Slum,
  author = {{Office of the Registrar General and Census Commissioner, India}},
  title = {Census of India 2011: Housing Stock, Amenities and Assets in Slums},
  year = {2011},
  url = {https://censusindia.gov.in/nada/index.php/catalog/42602},
  urldate = {2026-11-16},
  note = {Census 2011 reference year; includes the proportion of slum households in metropolitan cities}
}

@online{sra_mumbai_slums_2016,
  author = {{Slum Rehabilitation Authority (SRA), Brihanmumbai}},
  title = {Mumbai Slum Boundaries (2016)},
  year = {2016},
  url = {https://github.com/ramSeraph/indian_admin_boundaries/releases/tag/urban},
  urldate = {2026-11-28},
  note = {Original source: Urban Management Division, National Informatics Centre (\url{https://umd.nic.in/sra/}); archived in \texttt{ramSeraph/indian\_admin\_boundaries} (urban release, 22 August 2025)}
}

@article{Hope2003,
  title = {Socioeconomics drive urban plant diversity},
  volume = {100},
  url = {https://doi.org/10.1073/pnas.1537557100},
  DOI = {10.1073/pnas.1537557100},
  number = {15},
  journal = {Proceedings of the National Academy of Sciences of the United States of America},
  author = {Hope, Diane and Gries, Corinna and Zhu, Weixing and Fagan, William F. and Redman, Charles L. and Grimm, Nancy B. and Nelson, Amy L. and Martin, Chris and Kinzig, Ann},
  year = {2003},
  pages = {8788--8792}
}

@article{Chamberlain2019,
  title = {The relationship between wealth and biodiversity: A test of the {Luxury Effect} on bird species richness in the developing world},
  volume = {25},
  url = {https://doi.org/10.1111/gcb.14682},
  DOI = {10.1111/gcb.14682},
  number = {9},
  journal = {Global Change Biology},
  author = {Chamberlain, Dan E. and Henry, Dominic A. W. and Reynolds, Chevonne and Caprio, Enrico and Amar, Arjun},
  year = {2019},
  pages = {3045--3055}
}

@inproceedings{Ester1996,
  title = {A density-based algorithm for discovering clusters in large spatial databases with noise},
  booktitle = {Proceedings of the Second International Conference on Knowledge Discovery and Data Mining ({KDD}'96)},
  publisher = {AAAI Press},
  author = {Ester, Martin and Kriegel, Hans-Peter and Sander, Jörg and Xu, Xiaowei},
  year = {1996},
  pages = {226--231}
}

@misc{Sirko2021,
  title = {Continental-Scale Building Detection from High Resolution Satellite Imagery},
  author = {Sirko, Wojciech and Kashubin, Sergii and Ritter, Marvin and Annkah, Abigail and Bouchareb, Yasser Salah Eddine and Dauphin, Yann and Keysers, Daniel and Neumann, Maxim and Cisse, Moustapha and Quinn, John},
  year = {2021},
  eprint = {2107.12283},
  archivePrefix = {arXiv},
  primaryClass = {cs.CV},
  doi = {10.48550/arXiv.2107.12283},
  url = {https://arxiv.org/abs/2107.12283}
}

@misc{Sirko2023,
  title = {High-Resolution Building and Road Detection from {Sentinel-2}},
  author = {Sirko, Wojciech and Brempong, Emmanuel Asiedu and Marcos, Juliana T. C. and Annkah, Abigail and Korme, Abel and Hassen, Mohammed Alewi and Sapkota, Krishna and Shekel, Tomer and Diack, Abdoulaye and Nevo, Sella and Hickey, Jason and Quinn, John},
  year = {2023},
  eprint = {2310.11622},
  archivePrefix = {arXiv},
  primaryClass = {cs.CV},
  doi = {10.48550/arXiv.2310.11622},
  url = {https://arxiv.org/abs/2310.11622}
}

@article{GUO202334,
title = {SDGSAT-1: the world’s first scientific satellite for sustainable development goals},
journal = {Science Bulletin},
volume = {68},
number = {1},
pages = {34-38},
year = {2023},
issn = {2095-9273},
doi = {https://doi.org/10.1016/j.scib.2022.12.014},
url = {https://www.sciencedirect.com/science/article/pii/S2095927322005928},
author = {Huadong Guo and Changyong Dou and Hongyu Chen and Jianbo Liu and Bihong Fu and Xiaoming Li and Ziming Zou and Dong Liang}
}

@misc{sra_umd_nic_in,
  title   = {{Slum Rehabilitation Authority (SRA) --- Urban Management Division, National Informatics Centre}},
  author  = {{Urban Management Division, National Informatics Centre}},
  year    = {2026},
  url     = {https://umd.nic.in/sra/},
  urldate = {2026-11-30},
  note    = {Accessed: 2026-11-30}
}
\end{document}